%% file: main.tex
\documentclass[10pt,twocolumn,letterpaper]{article}

\usepackage[pagenumbers]{cvpr} % To force page numbers, e.g. for an arXiv version

\input{preamble}

\definecolor{cvprblue}{rgb}{0.21,0.49,0.74}
\usepackage[pagebackref,breaklinks,colorlinks,allcolors=cvprblue]{hyperref}

\def\confName{CVPR}
\def\confYear{2027}

\title{PRESS: Pooled Regional Gene Expression for Nuclear Instance Segmentation and Subtyping in H\&E Images}

\author{
Yi Tian$^{1}$ \quad Ruiyang Yan$^{2}$ \quad Ruochen Liu$^{3}$ \quad Wen Yuxin$^{1}$\\
Jingxin Liu$^{4}$ \quad Tianyi Zhang$^{1}$ \quad Zeyu Liu$^{1}$ \quad Xiangyu Zhao$^{5}$\\
{\normalsize $^{1}$National University of Singapore, Singapore}\\
{\normalsize $^{2}$Sun Yat-sen University, China}\\
{\normalsize $^{3}$University of Liverpool, United Kingdom}\\
{\normalsize $^{4}$Xi'an Jiaotong-Liverpool University, China}\\
{\normalsize $^{5}$Monash University, Australia}
}

\begin{document}
\maketitle
\input{sec/0_abstract}    
\input{sec/1_intro}
\input{sec/2_related_work}
\input{sec/3_method}
\input{sec/4_experiments}
\input{sec/5_conclusion}
\raggedbottom
\section*{LLM Usage Statement}
OpenAI Codex assisted in organizing the research narrative, drafting and editing the manuscript, preparing experimental and evaluation code, checking reported metrics, and formatting figures and tables. The H\&E images, model predictions, and reference masks shown in the results come from the experimental data and model outputs.
\clearpage
{
    \small
    \bibliographystyle{ieeenat_fullname}
    \bibliography{main}
}


\end{document}

%% file: preamble.tex
\ifdefined\pdfsuppressptexinfo
\fi

\usepackage{tikz}
\usetikzlibrary{arrows.meta,positioning,calc,fit,backgrounds}
\DeclareMathOperator{\TopK}{TopK}
\DeclareMathOperator{\softmax}{softmax}

\newcommand{\calC}{\mathcal{C}}

\newcommand{\calQ}{\mathcal{Q}}

%% file: sec/0_abstract.tex
\begin{abstract}
In digital pathology, hematoxylin and eosin (H\&E) images reveal the shapes and positions of individual nuclei, yet nuclei from different cell subtypes can look alike.
Spatial transcriptomics helps distinguish these subtypes by measuring gene expression at spots, each covering a small group of cells at a known location.
However, dense spot profiling is costly, so some studies collect a single pooled RNA profile per region of interest (ROI).
This profile can indicate which subtypes are present but cannot locate their nuclei.
Using RNA only to label existing masks leaves segmentation dependent on visual morphology.
A subtype that dominates an individual ROI may still be omitted from the prompt list if it rarely dominates during training.
We present Pooled Regional Gene Expression for Nuclear Instance Segmentation and Subtyping in H\&E Images (\textbf{PRESS}).
PRESS uses each ROI's pooled RNA profile and a labeled single-cell reference to select subtype prompts that guide the segmentation and labeling of individual nuclei in the paired H\&E image.
Its minority-aware adapter gives the dominant subtype in a training ROI extra weight when that subtype seldom dominates other ROIs.
We evaluate PRESS by pooling Xenium RNA counts per ROI while retaining individual nuclear annotations.
Across five inference runs, PRESS achieves mean subtype macro-F1 scores of 31.51\% in breast, 29.60\% in ovary, and 23.84\% in pancreas.
With visual weights and candidate boxes fixed, regional guidance improves macro-F1 over image-only inference in all three organs.
For the three ovarian subtypes with the fewest annotated training nuclei, minority-aware training and checkpoint selection raise macro-F1 from 9.48\% with composition-only training to 21.15\%.
\end{abstract}

%% file: sec/1_intro.tex
\section{Introduction}
\label{sec:intro}
\input{figures/concept_comparison}

In digital pathology, segmentation models can delineate individual nuclei in hematoxylin and eosin (H\&E) images and distinguish broad cell classes such as epithelial and immune cells~\cite{hover_net_2019,cellvit_2024}. The resulting maps can show, for example, whether immune cells lie inside a tumor or along its boundary~\cite{cellular_neighborhoods_2020,tumor_microenvironment_interface_2021}. However, nuclei from different subtypes within the same class often look alike, making fine-grained typing difficult from appearance alone~\cite{hover_net_2019,lizard_2021}.

Cells with similar-looking nuclei can still express different genes. The original Visium spatial transcriptomics assay measures gene expression at known locations called \emph{spots}, each of which captures RNA from several neighboring cells~\cite{spatial_transcriptomics_2016,visium_gene_expression_guide}. Profiling a dense grid of spots over large tissue areas is costly~\cite{moses_museum_2022,williams_introduction_2022}. A coarser alternative is to collect one pooled RNA profile per pathologist-selected region of interest (ROI)~\cite{merritt_multiplex_2020,hong_regional_rna_2026}. This profile can indicate which subtypes are present in the ROI, but locating their nuclei requires the paired H\&E image.

One way to combine image and RNA evidence is to assign subtypes after segmentation. SpatioCell, for example, uses cell-type proportions estimated from spot RNA to label nuclei already segmented in H\&E~\cite{spatiocell_2026} (Fig.~\ref{fig:concept_comparison}a). By this stage, the nuclear masks are fixed. We use the pooled ROI profile to select subtype queries before mask prediction, so that each query guides the visual model as it delineates nuclei of that subtype.

This choice matters because a locally abundant subtype may dominate very few training ROIs. Of the 2,810 ovarian training ROIs with a unique dominant subtype, fallopian tube epithelium dominates 16 and tumor epithelium dominates 1,356. In ROIs where a minority subtype dominates, a model trained to fit regional compositions may still rank that subtype too low. If it falls outside the query list, even correctly segmented nuclei of that subtype cannot receive their true label.

In \textbf{PRESS}, a minority-aware adapter selects subtype queries from regional RNA before mask prediction (Fig.~\ref{fig:concept_comparison}b). It uses a labeled single-cell reference to combine expression evidence at the lineage and subtype levels. During training, we give a subtype greater weight when it is uniquely dominant in the current ROI but seldom dominates across training ROIs. If the adapter selects \emph{macrophage nucleus}, the visual model pairs this name with each candidate nuclear box obtained from H\&E and predicts a mask and confidence score for each pair. Each retained mask carries the subtype named by its query.

To evaluate \textbf{PRESS}, we treat each $256\times256$-pixel H\&E image patch as one ROI, pool its Xenium counts, and retain the nuclear masks and subtype annotations. A true positive requires both the mask and the subtype to match the same reference nucleus. We evaluate infrequent subtypes by averaging instance F1 over the least frequent half of each organ's subtypes, ranked by training nucleus count. To isolate the effect of adapter training, we hold the adapter architecture and query budget fixed and compare composition-only training with inverse-frequency supervision and minority-aware checkpoint selection (Table~\ref{tab:ga}).

To sum up, the contributions of this work consist of the
following aspects:
\begin{itemize}
  \item We formulate the task of regional RNA-guided nuclear instance segmentation and subtyping. Given an H\&E image and a single pooled RNA profile for the corresponding region of interest (ROI), the goal is to produce a subtype-labeled mask for each detected nucleus.
  \item We introduce \textbf{PRESS}, an end-to-end inference framework that uses regional RNA to select subtype names as text prompts before mask prediction. These prompts guide MedSAM3 in segmenting candidate nuclei in the paired H\&E image, and each retained mask receives the subtype label of the prompt that produced it.
  \item We design a minority-aware adapter that uses a labeled single-cell reference to rank candidate subtypes from regional RNA. When a training ROI has a single dominant subtype, the adapter gives that subtype greater weight if it seldom dominates other training ROIs.
  \item With visual weights and candidate nuclear boxes held fixed, PRESS improves subtype macro-F1 over the image-only MedSAM3 (fine-tune) baseline by 12.83, 9.69, and 9.75 percentage points in breast, ovary, and pancreas, respectively (Table~\ref{tab:visual-adaptation}). In ovary, minority-aware training and checkpoint selection raise low-frequency macro-F1 from 9.48\% under composition-only training to 21.15\% (Table~\ref{tab:ga}).
\end{itemize}

%% file: figures/concept_comparison.tex
% Single-column concept comparison using the editable author artwork.
\begin{figure}[t]
\centering
\includegraphics[trim={261bp 135bp 222bp 85bp},clip,width=\linewidth]{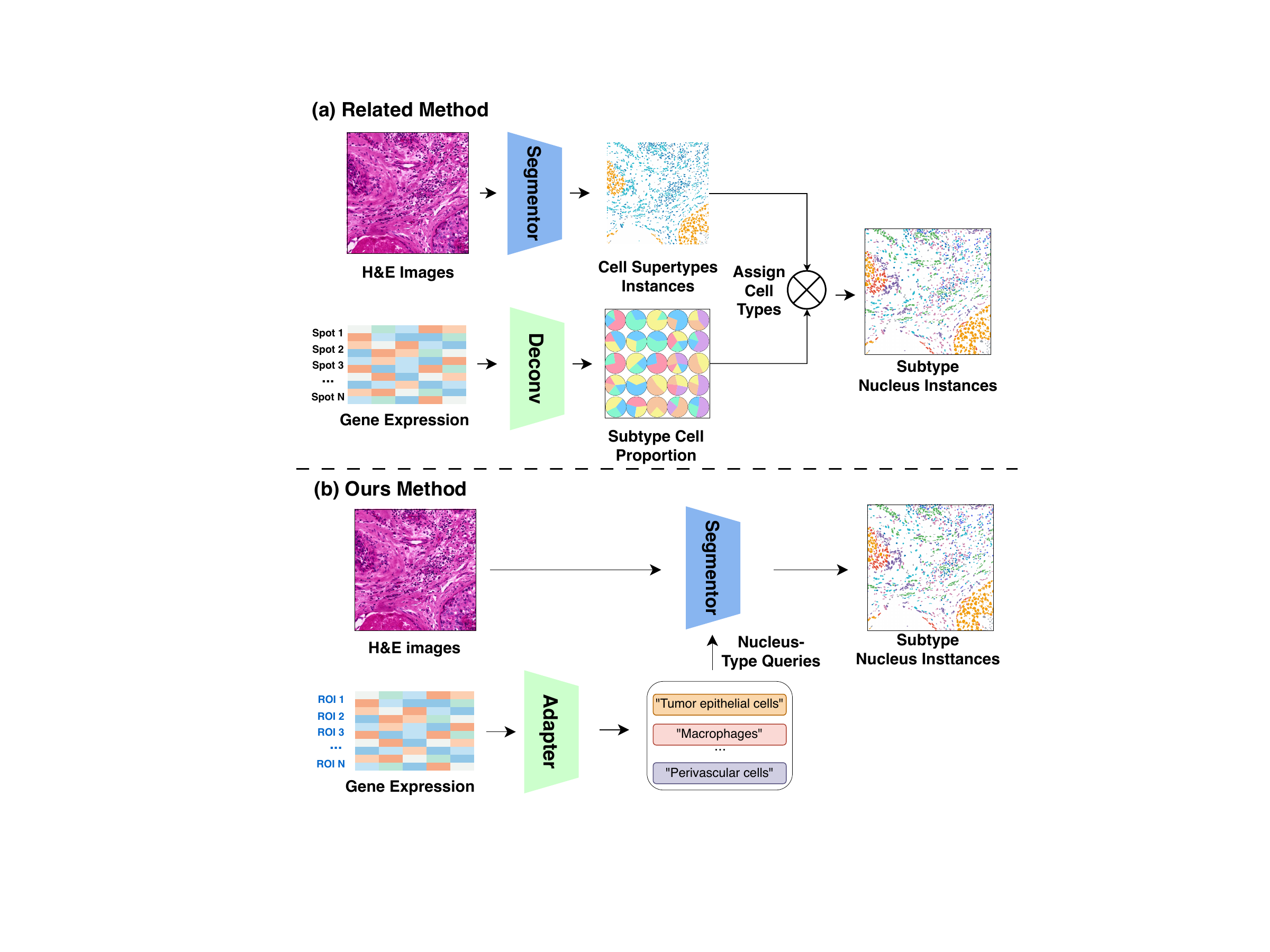}
\caption{\textbf{Spot- and ROI-level RNA for nuclear segmentation and typing.}
(a) Image segmentation delineates individual nuclei in H\&E and assigns each a broad cell class. In parallel, deconvolution estimates subtype proportions from RNA pooled within each spot (e.g., \emph{Spot~1}). These proportions and broad classes are combined to assign subtypes to the segmented nuclei.
(b) PRESS uses a single RNA profile pooled across an entire region (e.g., \emph{ROI~1}) to select subtype prompts such as \emph{macrophage nucleus}. These prompts guide segmentation in the paired H\&E image, yielding a mask and subtype label for each detected nucleus.}
\label{fig:concept_comparison}
\end{figure}

%% file: sec/2_related_work.tex
\section{Related Work}
\label{sec:related}

\subsection{Nuclear Segmentation, Typing, and Text Queries}
\label{sec:related_nuclei}

HoVer-Net uses nuclear shape and spatial offsets to separate touching nuclei and classify them in H\&E images~\cite{hover_net_2019}.
CellViT and CellViT++ use transformer representations for nuclear segmentation and classification~\cite{cellvit_2024,cellvit_plusplus_2026}.
Promptable segmentation models let the user specify a target.
SAM predicts masks from geometric prompts~\cite{sam_2023}, and MedSAM and microSAM adapt promptable segmentation to medical and microscopy images~\cite{medsam_2024,microsam_2025}.
SAM~3 and MedSAM3 use concept prompts to specify the target instances~\cite{sam3_2026,medsam3_2025}.

Image--text representations~\cite{clip_2021} also support segmentation over a supplied vocabulary, for example through side adapters or aggregation of image--text matching scores~\cite{side_adapter_network_2023,cat_seg_2024}.
Simple-ViLMedSAM studies medical segmentation with text prompts~\cite{simple_vilmedsam_2026}, and IVAAN links nuclear appearance to attribute-guided language descriptions~\cite{ivaan_2026}.
In our setting, the RNA profile for each ROI determines the choice of subtype prompts.

\subsection{Cell-Type Deconvolution of Regional Gene Expression}
\label{sec:related_spatial}

Cell-type deconvolution uses single-cell reference profiles to estimate which cell types contribute to a mixed RNA measurement and in what proportions.
Stereoscope learns expression distributions for each reference cell type and uses them to estimate cell-type proportions at each spot~\cite{stereoscope_2020}.
RCTD estimates mixture proportions while accounting for differences between the reference and spatial sequencing platforms~\cite{rctd_2022}.
Cell2location estimates the abundance of each reference cell type at each measured location~\cite{cell2location_2022}.
A spot-level estimate describes a local neighborhood, while an estimate from one pooled profile per ROI describes the region as a whole.

Mapping methods can also recover composition by linking reference cells to spots.
Tangram learns weights so that the combined expression of mapped reference cells approximates the measured spot profiles~\cite{tangram_2021}. CytoSPACE assigns individual reference cells to spots subject to estimates of overall cell-type fractions and the number of cells per spot~\cite{cytospace_2023}.
Loki Decompose applies Tangram to OmiCLIP embeddings. For RNA inputs, OmiCLIP converts a ranked list of highly expressed genes into a vector for each reference cell and each spot. Summing the mapping weights by cell type gives the estimated composition of each spot~\cite{loki_omiclip_2025}.
In a triple-negative breast cancer specimen, the authors evaluated these estimates against Xenium-derived proportions of tumor epithelial, immune, and stromal cells~\cite{loki_omiclip_2025}.
We apply the RNA-based procedure to pooled RNA from each ROI with the same reference cells grouped by subtype and by broad lineage. Our adapter uses both estimates to rank subtype queries for each ROI.

%% file: sec/3_method.tex
\section{Method}
\label{sec:method}

\input{figures/framework}

\subsection{Framework Overview}
\label{sec:formulation}

PRESS takes an H\&E image $I_R$ and one pooled RNA profile $e_R$ from the same ROI $R$ and returns a subtype-labeled mask for each detected nucleus (Fig.~\ref{fig:framework}). The RNA profile provides evidence about which subtypes are present in the ROI. To select the subtypes to look for, the molecular branch compares the profile with a labeled single-cell reference. A minority-aware adapter combines estimates for broad cell classes and their subtypes to rank the organ's subtype vocabulary $\calC$. The highest-ranked names become text prompts such as \emph{macrophage nucleus}.

The visual branch locates candidate nuclei in $I_R$. For each candidate box, the segmenter uses the local appearance and each selected prompt to predict a nuclear mask and a confidence score. PRESS filters overlapping predictions and assigns each retained mask the subtype named by the prompt that produced it.

\subsection{Image-Derived Proposals and Conditional Masks}
\label{sec:visual}

Cellpose-SAM~\cite{cellpose_sam_2025} supplies boxes $b_{Ri}$ around candidate nuclei in $I_R$.
A MedSAM3 predictor~\cite{medsam3_2025}, based on the concept-prompting interface of SAM~3~\cite{sam3_2026}, evaluates a box together with the text $t_c$ naming subtype $c$,
\begin{equation}
(M_{Ri,c},a_{Ri,c})=f_{\theta}(I_R,b_{Ri},t_c).
\label{eq:visual}
\end{equation}
Here $M_{Ri,c}$ is the predicted nuclear mask and $a_{Ri,c}$ its response score. Section~\ref{sec:routing} defines the query set.

We train the visual predictor first with a generic nucleus prompt and then with prompts for broad cell classes. During organ-specific fine-tuning, the generic prompt and the matching lineage and subtype prompts share the annotated mask. A mismatched lineage prompt and two mismatched subtype prompts have empty target masks. The trained visual weights remain fixed during molecularly guided inference.

\input{figures/minority_adapter}
\subsection{Regional Molecular Support for Cell Subtypes}
\label{sec:molecular}

We rank the expressed genes in each reference cell and target ROI by raw count. We encode up to 20 gene symbols using the frozen OmiCLIP transcriptomic encoder~\cite{loki_omiclip_2025}, which yields a 768-dimensional, unit-normalized embedding.
Loki Decompose maps reference embeddings to target embeddings using Tangram's cluster mapping~\cite{tangram_2021}, fit jointly over each split with uniform target density. We group the same reference cells first by subtype to estimate $q_R$, then by parent label to estimate $p_R$. Each vector is normalized over its labels. The entry $q_{R,c}$ measures relative support for querying subtype $c$ in ROI $R$. The visual predictor determines the number and locations of the responding nuclei.

\subsection{Minority-Aware Selection of Cell-Type Queries}
\label{sec:routing}

We refine subtype support at two levels of the reference hierarchy. Let $\calC_g$ contain the subtypes of parent $g$ and $g(c)$ denote the parent of $c$. After adding $10^{-6}$ to each entry of $q_R$ and $p_R$ and renormalizing each vector, we factor $q_R$ into the parent total $Q_{R,g}=\sum_{j\in\calC_g}q_{R,j}$ and the within-parent share $r_{R,c}=q_{R,c}/Q_{R,g(c)}$.

The shared MLP takes $[q_R,p_R,Q_R,p_R-Q_R]$, giving $C+9$ inputs for $C$ subtypes and three parents (Fig.~\ref{fig:minority-adapter}). Two linear heads map its 32-dimensional output to parent and subtype residuals $\delta^P_R,\delta^C_R$~\cite{clip_adapter_2023,dirichlet_calibration_2019}. Dropping $R$, we compute
\begin{equation}
\begin{aligned}
  \widehat Q &= \softmax(\log Q+\delta^P),\\
  \widehat r_{\calC_g} &= \softmax(\log r_{\calC_g}+\delta^C_{\calC_g}),\\
  \widehat q_c &= \widehat Q_{g(c)}\,\widehat r_c .
\end{aligned}
\label{eq:hierarchical-update}
\end{equation}
Adding a residual in log space scales its baseline by $e^\delta$ before normalization. For tumor epithelium, $\widehat Q$ sets total epithelial support and $\widehat r$ the tumor share. Zero-initialized heads recover $q$.

For a batch of $B$ training ROIs, we add inverse-frequency cross-entropy to the composition loss $\mathcal L_{\rm comp}$,
\begin{equation}
\mathcal L_{\rm adapter}=\mathcal L_{\rm comp}
 -\frac{1}{B}\sum_{R\in U} w_{d_R}\log \hat q_{R,d_R}.
\label{eq:ga-objective}
\end{equation}
In each ROI in $U$, one subtype $d_R$ has strictly more annotated cells than any other. Its weight $w_{d_R}$ is inversely proportional to the number of training ROIs it dominates, capped at 20. Ties contribute only to $\mathcal L_{\rm comp}$. Checkpoint selection favors correct dominant labels for subtypes present in few training ROIs.

\paragraph{Subtype queries.}
In the ROI setting, all candidate boxes in ROI $R$ share the prompts $\{t_c:c\in\calQ_R\}$ for $\calQ_R=\TopK(\hat q_R,k)$ in Eq.~\eqref{eq:visual}. If macrophage and endothelial rank highest, $k=2$ queries both. Full budget queries the organ vocabulary.

\subsection{Retaining and Typing Nuclear Instances}
\label{sec:instances}

We keep responses with $a_{Ri,c}>\tau$, apply cross-type non-maximum suppression by response score, and consolidate duplicate instances across overlapping image patches. Each surviving mask takes the subtype of its originating query.

%% file: figures/framework.tex
\begin{figure*}[t]
\centering
% Leave a 7 bp border around the artwork on the exported draw.io page.
\includegraphics[trim={123bp 125bp 137bp 176bp},clip,width=\linewidth]{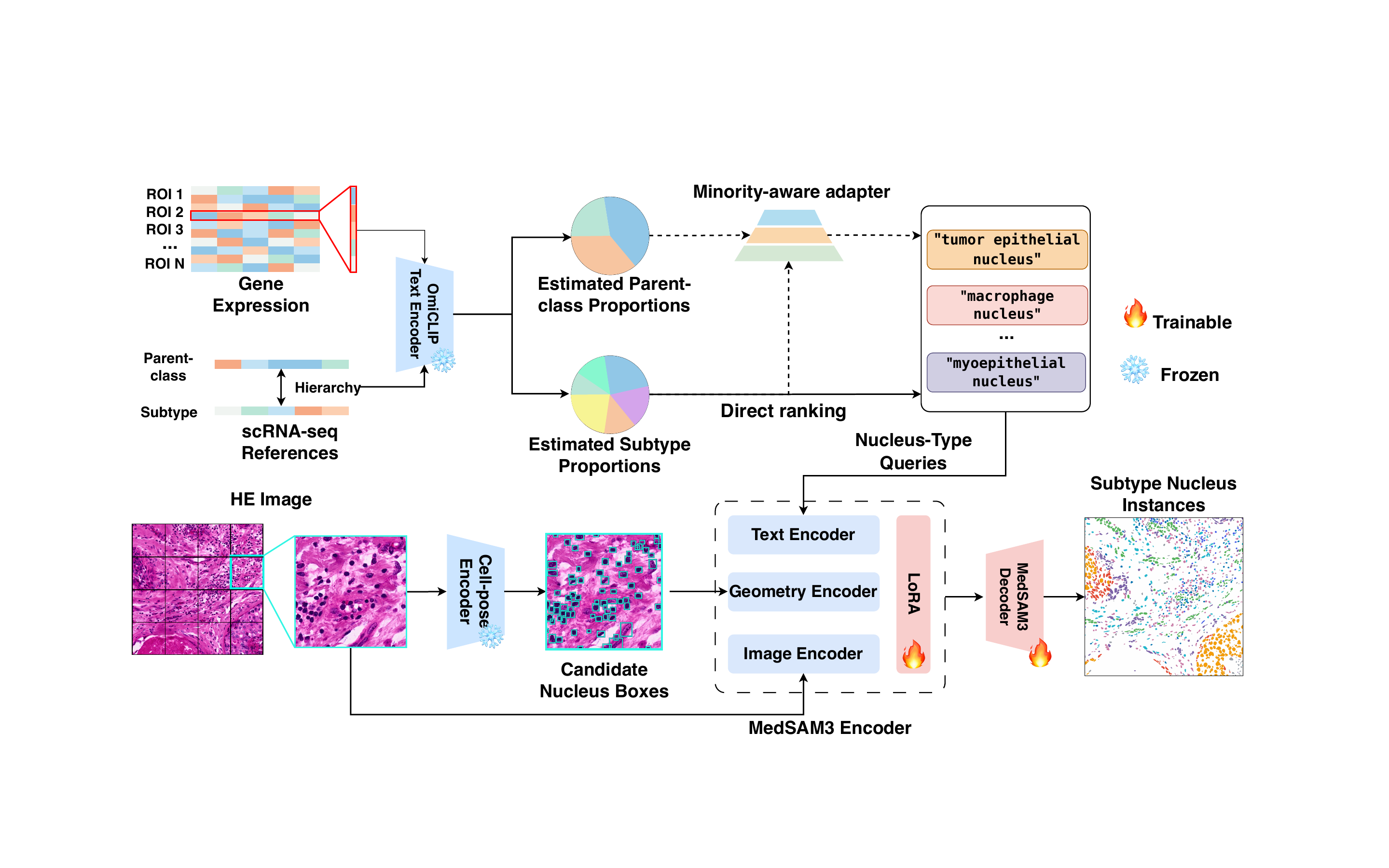}
\caption{\textbf{End-to-end inference from paired histology and regional expression.} In the upper, dashed path, the minority-aware adapter combines parent and subtype estimates to refine regional subtype scores. The lower path shows direct ranking, the control in Table~\ref{tab:ga}. All candidate boxes in the ROI share its subtype prompts. For each box, MedSAM3 predicts a mask and score for each prompt. Each retained mask carries the subtype named by its prompt.}
\label{fig:framework}
\end{figure*}

%% file: figures/minority_adapter.tex
\begin{figure}[!t]
\centering
\includegraphics[trim={28bp 444bp 701bp 9bp},clip,width=1\linewidth]{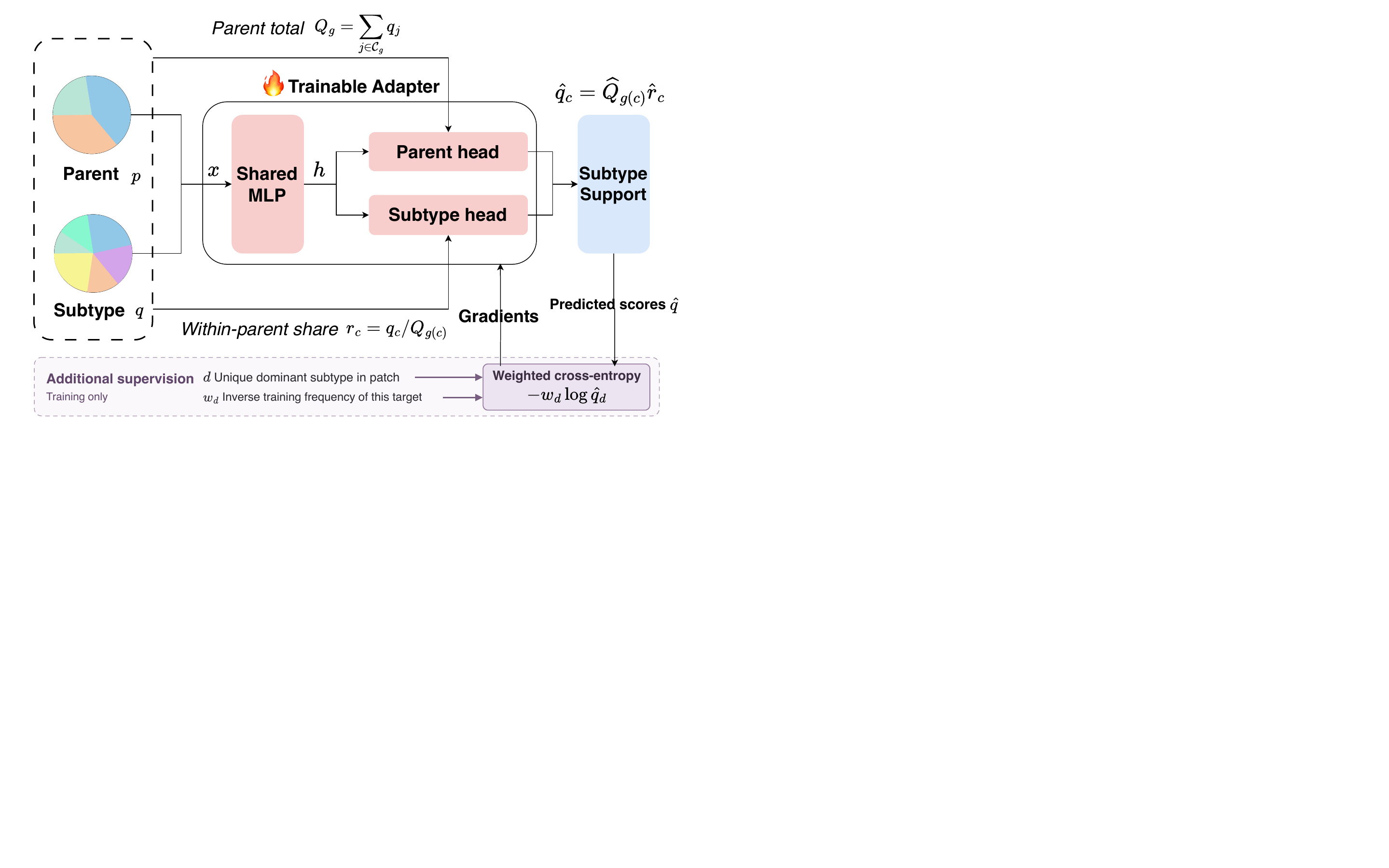}
\caption{\textbf{Minority-aware subtype scoring.} Given $x=[q,p,Q,p-Q]$, the shared MLP and two heads refine parent totals and within-parent shares. Each training image patch defines one ROI. Cross-entropy on $\hat q_d$ updates all three modules when $d$ is uniquely dominant in that ROI. Subtypes that dominate fewer training ROIs receive larger weights.}
\label{fig:minority-adapter}
\end{figure}

%% file: sec/4_experiments.tex
\section{Experiments}
\label{sec:experiments}

\subsection{Data and evaluation}
\label{sec:evaluation}
We evaluate PRESS on paired H\&E images and Xenium measurements from breast, ovarian, and pancreatic tissue~\cite{integrated_xenium_analysis_2023}. In the main benchmark, each $256\times256$-pixel H\&E image patch defines one ROI. For ROI-level RNA (Patch256), we pool Xenium counts from all eligible cells centered in the ROI, regardless of subtype, and evaluate ROIs with nonzero pooled expression. For spot-level RNA (Spot256), we pool counts separately for each square on a registered grid, producing one profile per pseudo-spot and retaining its position relative to the image patch. In both settings, registered Xenium nuclear masks and the subtype annotations of their source cells provide the ground truth.

\input{tables/01-visual-adaptation}
\input{tables/02-molecular-input}
\paragraph{Evaluation metrics.}
Our primary metric, subtype macro-F1, gives each subtype equal weight within an organ. A true positive requires a one-to-one match between a predicted and a reference mask at intersection over union (IoU) $>0.5$ and agreement on the subtype. A wrong subtype incurs a false positive for the predicted subtype and a false negative for the reference subtype. For low-frequency macro-F1, we average test F1 over the subtypes with the fewest distinct annotated training nuclei (four of eight each in breast and pancreas, three of seven in ovary). We also report mean subtype Dice for foreground overlap and mean subtype panoptic quality (mPQ) for joint detection and mask quality~\cite{panoptic_segmentation_2019}.

\textit{Nuclear detection F1 (N-score).}
We drop the subtype labels and match predicted and reference masks one-to-one at IoU $>0.5$. Let $T$ be the number of matched pairs, $F$ the number of unmatched predictions in the valid scoring area, and $U$ the number of unmatched reference nuclei. We pool these counts across the organ and report
\begin{equation}
    \text{N-score} = 100\,\frac{2T}{2T+F+U}.
    \label{eq:eval-nscore}
\end{equation}
A mask that meets the IoU threshold can therefore count as a correct detection even when its subtype is wrong.

\textit{Mutual nearest-neighbor subtype accuracy (MNN ACC).}
Following SpatioCell~\cite{spatiocell_2026}, we pair a predicted nucleus with a reference nucleus when their centroids are each other's nearest neighbors and lie within 20 pixels of each other in the native H\&E image. Let $\mathcal{M}$ be the resulting pairs with an evaluated reference subtype, pooled across sections of the organ. With $\hat y_i$ and $y_j$ denoting the predicted and reference labels, respectively, we report
\begin{equation}
    \text{MNN ACC} = \frac{100}{|\mathcal{M}|}
      \sum_{(i,j)\in\mathcal{M}} \mathbf{1}[\hat y_i=y_j].
    \label{eq:eval-mnn}
\end{equation}
The sum counts pairs with the same subtype label. Each method has its own denominator because its predicted nuclei determine which pairs can be formed. For example, in one ovarian Patch256 run, 3,069 of the 4,927 pairs for PRESS had the same subtype label, giving 62.29\% accuracy.

\input{figures/region_cases}
\subsection{Baselines and comparison protocol}
\label{sec:baselines}
The image-only baselines use MedSAM3 pretrained on PanNuke and CoNIC~\cite{pannuke_2020,conic_challenge_2024,lizard_2021}, with or without subsequent fine-tuning on the target organ using LoRA~\cite{lora_2022}. The fine-tuned MedSAM3 baseline evaluates every subtype prompt on each candidate nucleus. PRESS uses the same visual weights and candidate boxes for RNA-guided inference. The image-only baseline scores each subtype independently, while PRESS assigns each retained mask the subtype of its selected prompt.

We compare PRESS with SpatioCell~\cite{spatiocell_2026}, which first segments nuclei from H\&E and then assigns subtypes using local expression estimates. Both methods use the same organ-specific single-cell reference, target genes, and test image patches within each sampling condition. In the ROI setting, each method receives one pooled expression profile per ROI. In the spot setting, PRESS selects prompts for each pseudo-spot. A candidate nucleus uses the prompts for the spot containing its center or the full subtype vocabulary if its center lies outside all spots. SpatioCell uses its published spot assignment procedure. For each organ, validation macro-F1 selects the query budget per ROI. We use that budget per spot as well. For the matched-input comparison, we report the mean and sample standard deviation across five inference runs with consecutive random seeds.

\subsection{Nuclear subtyping with regional expression}
\label{sec:main-results}
\paragraph{Effect of regional RNA on image-based predictions.}
With the visual weights and nuclear proposals held fixed, RNA-guided inference improves macro-F1 over image-only inference by 12.83 points in breast, 9.69 in ovary and 9.75 in pancreas (Table~\ref{tab:visual-adaptation}). Dice and mPQ also increase in all three organs. For example, instance F1 for breast alveolar epithelial nuclei rises from 20.48\% to 59.73\% and for pancreatic acinar nuclei from 12.17\% to 46.28\%. These gains fit the complementary information in the two inputs. Histology supplies a candidate nucleus whose appearance may suit several related subtypes. Regional RNA narrows the subtype prompts that can produce a mask at that location.

\input{figures/query_budget}
\paragraph{Nuclear localization and subtype assignment on matched ROI inputs.}
With one profile per ROI, PRESS improves over SpatioCell on all three breast metrics, including a 2.57-point gain in macro-F1 (Table~\ref{tab:molecular-input}). The ovarian results show how regional queries can help with subtyping even when nuclear detection scores are similar. N-score is 67.66\% for PRESS and 68.11\% for SpatioCell, while subtype agreement among eligible centroid pairs is 62.29\% for PRESS and 58.34\% for SpatioCell. Figure~\ref{fig:region-cases} illustrates this distinction. In the selected breast and ovarian fields, both methods delineate tumor epithelial nuclei. PRESS retains the tumor epithelial label, whereas SpatioCell assigns myoepithelial and fallopian tube epithelial labels, respectively.

The upper panels of Fig.~\ref{fig:subtype-f1} show which subtypes contribute to the organ-level results. PRESS gains 8.27 F1 points for breast alveolar epithelial nuclei and 8.15 for myoepithelial nuclei. In pancreas, SpatioCell scores higher for macrophage, tumor epithelial and fibroblast nuclei and achieves a macro-F1 of 24.14\% versus 23.84\% for PRESS.

The lower panels relate the same F1 differences to subtype prevalence in each organ's test set. In pancreas, the difference tends to favor PRESS on less prevalent subtypes (Spearman's $\rho=-0.74$). Ductal epithelial nuclei account for 0.99\% of annotated test nuclei in pancreas, and PRESS leads by 3.51 F1 points on this subtype. The association is weaker in breast ($\rho=-0.26$) and near zero in ovary ($\rho=0.11$), although PRESS gains 6.29 points on fallopian tube epithelium, the least prevalent ovarian subtype (2.77\%). Weighting subtype F1 inversely by training nucleus count favors PRESS in all three organs.

\paragraph{Effect of molecular sampling scale.}
With the image patch size fixed, localized spot profiles yield higher N-scores for PRESS in all three organs (Table~\ref{tab:molecular-input}). Mean macro-F1 rises to 32.41\% in breast and falls slightly to 29.06\% in ovary and 23.53\% in pancreas. Spot profiles allow nearby candidates to receive different query lists. They also change which nuclei receive molecular guidance, since candidates outside all spots receive the full vocabulary. These results suggest that spatially finer RNA can improve detection while its value for subtyping depends on which queries reach each candidate.

\subsection{Ablations}
\label{sec:ablation}
\paragraph{Number of subtype queries.}
With direct ranking by regional RNA support (Fig.~\ref{fig:query-budget}), validation subtype macro-F1 peaks at two queries per ROI in breast and ovary and at one in pancreas. In ovary, expanding from two queries to all seven raises N-score from 73.35\% to 74.86\% but lowers subtype macro-F1 from 29.71\% to 11.31\%. Every extra prompt gives the visual model another opportunity to recover a nucleus, and also introduces a competing label for each candidate box. A newly detected mask can thus improve N-score even if the winning prompt assigns the wrong subtype.

For full PRESS, validation macro-F1 selects one query in all three organs. Nonempty validation ROIs contain on average 2.80, 2.86 and 3.73 annotated subtypes in breast, ovary and pancreas, respectively. Yet the locally dominant subtype accounts for 66.0\%, 65.9\% and 58.0\% of eligible nuclei per ROI on average. This concentration helps explain why one well-chosen query performs well even in mixed ROIs. When a rare subtype dominates locally, the same strategy depends on giving that subtype the first rank.

\input{tables/03-ga}
\paragraph{Minority-aware adapter training.}
Minority-aware training produces its largest low-frequency gains in breast and ovary (Table~\ref{tab:ga}). At one query per ROI, the two learned variants share the same visual model and adapter architecture. Adding dominant-subtype supervision and minority-aware checkpoint selection raises low-frequency macro-F1 by 8.63 points in breast and 11.67 in ovary, compared with gains of 2.79 and 6.03 points over all subtypes. The corresponding pancreatic gains are 0.14 and 0.07 points.

A subtype can dominate a handful of ROIs and still contribute little to a loss averaged across the training set. With one query per ROI, its rank determines whether any candidate box there can receive its label. Our training objective gives these locally dominant labels more weight. In ovary, for example, fallopian tube epithelium dominates 16 training ROIs. Its test F1 rises from 4.59\% with composition-only training to 25.90\% with minority-aware training, and T/NK F1 rises from 15.86\% to 25.94\%. Across the three low-frequency ovarian subtypes, direct ranking scores 21.14\%, composition-only training 9.48\%, and minority-aware training 21.15\%. The additional supervision and checkpoint selection preserve low-frequency performance when the adapter is trained to estimate regional composition.

%% file: tables/01-visual-adaptation.tex
\begin{table}[t]
\centering
\caption{\textbf{Image-only and ROI RNA-guided nuclear subtyping.} Ours uses the minority-aware adapter and one pooled RNA profile per ROI, with the same visual weights and nuclear proposals as MedSAM3 (fine-tune). Scores are percentages.}
\label{tab:visual-adaptation}
\small\setlength{\tabcolsep}{2pt}\renewcommand{\arraystretch}{1.04}
\begin{tabular*}{\linewidth}{@{\extracolsep{\fill}}lccc@{}}
\toprule
Metric & \shortstack{MedSAM3\\(pre-train)} & \shortstack{MedSAM3\\(fine-tune)} & Ours \\
\midrule
\multicolumn{4}{@{}l}{\textbf{Breast}} \\
Macro-F1 & \(13.146\) & \(18.613\) & \(\mathbf{31.447}\) \\
Dice & \(11.122\) & \(17.386\) & \(\mathbf{32.410}\) \\
mPQ & \(9.483\) & \(13.768\) & \(\mathbf{23.478}\) \\
\midrule
\multicolumn{4}{@{}l}{\textbf{Ovary}} \\
Macro-F1 & \(10.041\) & \(19.914\) & \(\mathbf{29.600}\) \\
Dice & \(8.834\) & \(20.547\) & \(\mathbf{33.434}\) \\
mPQ & \(6.829\) & \(14.403\) & \(\mathbf{21.147}\) \\
\midrule
\multicolumn{4}{@{}l}{\textbf{Pancreas}} \\
Macro-F1 & \(8.797\) & \(14.094\) & \(\mathbf{23.845}\) \\
Dice & \(10.055\) & \(16.197\) & \(\mathbf{27.081}\) \\
mPQ & \(5.814\) & \(9.600\) & \(\mathbf{16.280}\) \\
\bottomrule
\end{tabular*}
\end{table}

%% file: tables/02-molecular-input.tex
\begin{table*}[t]
\centering
\caption{\textbf{Nuclear subtyping with ROI-level and spot-level RNA.} In both settings, the image patches are $256\times256$ pixels. Patch256 supplies one pooled profile per ROI and Spot256 supplies one profile per registered pseudo-spot. Both methods receive the same target genes for each profile. Scores are percentages (mean $\pm$ sample SD across five consecutive inference seeds).}
\label{tab:molecular-input}
\small\setlength{\tabcolsep}{4pt}\renewcommand{\arraystretch}{1.06}
\begin{tabular*}{\linewidth}{@{\extracolsep{\fill}}ll*{4}{c}@{}}
\toprule
 &  & \multicolumn{2}{c}{\textbf{Patch256}} & \multicolumn{2}{c}{\textbf{Spot256}} \\
\cmidrule(lr){3-4}\cmidrule(l){5-6}
Organ & Metric & Ours & SpatioCell & Ours & SpatioCell \\
\midrule
\textbf{Breast} & Macro-F1 & \(\mathbf{31.506}\,{\scriptstyle\pm\,0.136}\) & \(28.935\,{\scriptstyle\pm\,0.145}\) & \(\mathbf{32.405}\,{\scriptstyle\pm\,0.145}\) & \(28.809\,{\scriptstyle\pm\,0.151}\) \\
 & MNN ACC & \(\mathbf{53.317}\,{\scriptstyle\pm\,0.112}\) & \(50.894\,{\scriptstyle\pm\,0.116}\) & \(\mathbf{53.266}\,{\scriptstyle\pm\,0.189}\) & \(50.691\,{\scriptstyle\pm\,0.119}\) \\
 & N-score & \(\mathbf{72.656}\,{\scriptstyle\pm\,0.019}\) & \(69.302\,{\scriptstyle\pm\,0.000}\) & \(\mathbf{73.057}\,{\scriptstyle\pm\,0.014}\) & \(69.302\,{\scriptstyle\pm\,0.000}\) \\
\midrule
\textbf{Ovary} & Macro-F1 & \(\mathbf{29.600}\,{\scriptstyle\pm\,0.000}\) & \(28.868\,{\scriptstyle\pm\,0.264}\) & \(29.062\,{\scriptstyle\pm\,0.023}\) & \(\mathbf{29.096}\,{\scriptstyle\pm\,0.078}\) \\
 & MNN ACC & \(\mathbf{62.289}\,{\scriptstyle\pm\,0.000}\) & \(58.340\,{\scriptstyle\pm\,0.138}\) & \(\mathbf{62.444}\,{\scriptstyle\pm\,0.054}\) & \(58.056\,{\scriptstyle\pm\,0.041}\) \\
 & N-score & \(67.656\,{\scriptstyle\pm\,0.000}\) & \(\mathbf{68.111}\,{\scriptstyle\pm\,0.000}\) & \(\mathbf{68.718}\,{\scriptstyle\pm\,0.075}\) & \(68.044\,{\scriptstyle\pm\,0.000}\) \\
\midrule
\textbf{Pancreas} & Macro-F1 & \(23.841\,{\scriptstyle\pm\,0.035}\) & \(\mathbf{24.136}\,{\scriptstyle\pm\,0.093}\) & \(23.526\,{\scriptstyle\pm\,0.015}\) & \(\mathbf{24.285}\,{\scriptstyle\pm\,0.073}\) \\
 & MNN ACC & \(43.239\,{\scriptstyle\pm\,0.035}\) & \(\mathbf{47.695}\,{\scriptstyle\pm\,0.110}\) & \(40.480\,{\scriptstyle\pm\,0.052}\) & \(\mathbf{47.954}\,{\scriptstyle\pm\,0.043}\) \\
 & N-score & \(\mathbf{60.883}\,{\scriptstyle\pm\,0.000}\) & \(60.828\,{\scriptstyle\pm\,0.000}\) & \(\mathbf{61.152}\,{\scriptstyle\pm\,0.000}\) & \(60.828\,{\scriptstyle\pm\,0.000}\) \\
\bottomrule
\end{tabular*}
\par\smallskip
\begin{minipage}{\linewidth}\footnotesize\raggedright
MNN ACC is subtype accuracy among eligible mutual nearest-neighbor pairs. N-score is type-agnostic instance F1 at mask IoU $>0.5$. Bold marks the higher mean per organ and input.
\end{minipage}
\end{table*}

%% file: figures/region_cases.tex
\begin{figure*}[!t]
\centering
\includegraphics[width=\textwidth]{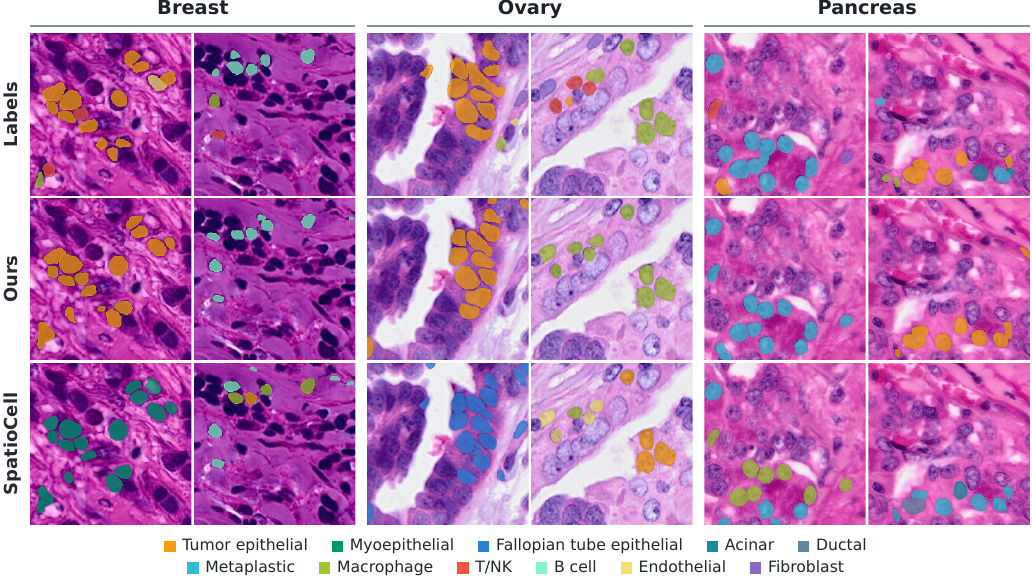}
\caption{\textbf{Nuclear subtype assignments on matched test image patches.} Each organ contributes two patches with different PRESS queries. Each column shows one H\&E patch, its registered Xenium labels and both methods' predictions for the evaluated nuclei. Both methods use the same target genes from one pooled ROI profile.}
\label{fig:region-cases}
\end{figure*}

\begin{figure*}[!t]
\centering
\includegraphics[width=.995\textwidth]{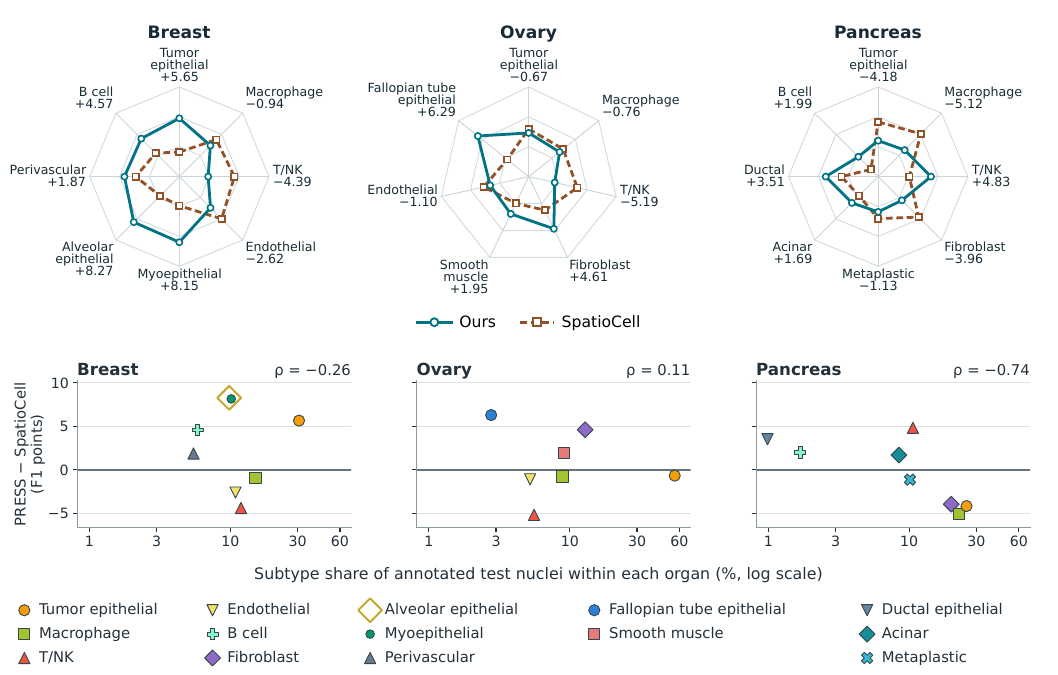}
\caption{\textbf{Subtype performance and prevalence with matched ROI-level RNA.} In the upper row, each spoke compares mean nuclear instance F1 across five inference runs on a subtype-specific scale shared by both methods. Signed labels give PRESS minus SpatioCell in F1 points. In the lower row, each point shows the same difference against the subtype's share of annotated test nuclei in that organ (log scale). Points above zero favor PRESS. Colors and symbols identify subtypes across organs. $\rho$ denotes Spearman's rank correlation.}
\label{fig:subtype-f1}
\end{figure*}

%% file: figures/query_budget.tex
\begin{figure}[!t]
\centering
\includegraphics[width=\linewidth]{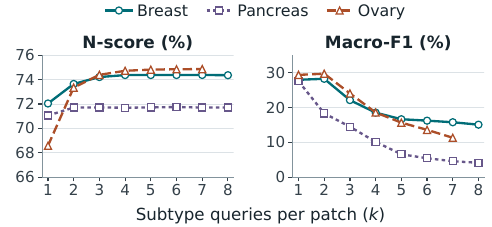}
\caption{\textbf{Query budget under direct ranking.} Each validation image patch defines one ROI, and $k$ is the number of subtype queries per ROI. N-score measures nuclear localization across subtypes. Macro-F1 also requires the correct subtype and gives each subtype equal weight. The full vocabulary has seven subtypes in ovary and eight in breast and pancreas.}
\label{fig:query-budget}
\end{figure}

%% file: tables/03-ga.tex
\begin{table}[t]
\centering
\caption{\textbf{Effect of adapter training on regional queries.} All variants use the same test ROIs and visual weights, with one query per ROI. Scores are nuclear instance F1 (\%) from a single inference run. Low-frequency macro-F1 covers the four subtypes with the fewest training nuclei in breast and pancreas and the three with the fewest in ovary.}
\label{tab:ga}
\footnotesize\setlength{\tabcolsep}{1.4pt}\renewcommand{\arraystretch}{1.07}
\begin{tabular*}{\linewidth}{@{\extracolsep{\fill}}lccc@{}}
\toprule
Query selection & Breast & Ovary & Pancreas \\
\midrule
\multicolumn{4}{@{}l}{\textit{Macro-F1}} \\
Direct ranking & \(30.294\) & \(29.483\) & \(23.003\) \\
Composition-only adapter & \(28.660\) & \(23.571\) & \(23.772\) \\
Ours & \(\mathbf{31.447}\) & \(\mathbf{29.600}\) & \(\mathbf{23.845}\) \\
\midrule
\multicolumn{4}{@{}l}{\textit{Low-frequency Macro-F1}} \\
Direct ranking & \(20.667\) & \(21.140\) & \(21.372\) \\
Composition-only adapter & \(12.100\) & \(9.482\) & \(21.832\) \\
Ours & \(\mathbf{20.730}\) & \(\mathbf{21.150}\) & \(\mathbf{21.974}\) \\
\bottomrule
\end{tabular*}
\end{table}

%% file: sec/5_conclusion.tex
\section{Conclusion}
\label{sec:conclusion}
One pooled expression profile per ROI can guide nuclear segmentation and typing in the paired H\&E image without spot coordinates. The minority-aware adapter selects candidate subtypes from regional expression. For each selected subtype, the visual model uses nuclear morphology to locate and segment individual nuclei. With visual weights and nuclear proposals held fixed, regional guidance improves subtype macro-F1 over the image-only baseline in breast, ovary, and pancreas.

\paragraph{Limitations and future work.}
Pooling measured Xenium counts preserves the platform's gene panel and sampling characteristics. Paired H\&E and RNA from microdissected regions would test transfer to independently measured regional profiles. Within an ROI containing multiple subtypes, every nucleus currently shares one candidate list. A subtype omitted at this step is unavailable to the mask predictor. Conditioning the list on morphology around each candidate nucleus could help recover rarer identities, an effect we can measure through subtype recall and false-positive masks.

%% file: main.bbl
\begin{thebibliography}{37}
\providecommand{\natexlab}[1]{#1}
\providecommand{\url}[1]{\texttt{#1}}
\expandafter\ifx\csname urlstyle\endcsname\relax
  \providecommand{\doi}[1]{doi: #1}\else
  \providecommand{\doi}{doi: \begingroup \urlstyle{rm}\Url}\fi

\bibitem[{10x Genomics}(2024)]{visium_gene_expression_guide}
{10x Genomics}.
\newblock \emph{{Visium Spatial Gene Expression Reagent Kits User Guide}},
  2024.
\newblock CG000239, Rev. H.

\bibitem[Andersson et~al.(2020)Andersson, Bergenstråhle, Asp, Bergenstråhle,
  Jurek, Fernández~Navarro, and Lundeberg]{stereoscope_2020}
Alma Andersson, Joseph Bergenstråhle, Michaela Asp, Ludvig Bergenstråhle,
  Aleksandra Jurek, José Fernández~Navarro, and Joakim Lundeberg.
\newblock {Single-cell and spatial transcriptomics enables probabilistic
  inference of cell type topography}.
\newblock \emph{Communications Biology}, 2020.

\bibitem[Archit et~al.(2025)Archit, Freckmann, Nair, Khalid, Hilt, Rajashekar,
  Freitag, Teuber, Spitzner, Contreras, Buckley, von Haaren, Gupta, Grade,
  Wirth, Schneider, Dengel, Ahmed, and Pape]{microsam_2025}
Anwai Archit, Luca Freckmann, Sushmita Nair, Nabeel Khalid, Paul Hilt, Vikas
  Rajashekar, Marei Freitag, Carolin Teuber, Melanie Spitzner, Constanza~Tapia
  Contreras, Genevieve Buckley, Sebastian von Haaren, Sagnik Gupta, Marian
  Grade, Matthias Wirth, Günter Schneider, Andreas Dengel, Sheraz Ahmed, and
  Constantin Pape.
\newblock {Segment Anything for Microscopy}.
\newblock \emph{Nature Methods}, 2025.

\bibitem[Biancalani et~al.(2021)Biancalani, Scalia, Buffoni, Avasthi, Lu,
  Sanger, Tokcan, Vanderburg, Segerstolpe, Zhang, Avraham-Davidi, Vickovic,
  Nitzan, Ma, Subramanian, Lipinski, Buenrostro, Brown, Fanelli, Zhuang,
  Macosko, and Regev]{tangram_2021}
Tommaso Biancalani, Gabriele Scalia, Lorenzo Buffoni, Raghav Avasthi, Ziqing
  Lu, Aman Sanger, Neriman Tokcan, Charles~R. Vanderburg, Åsa Segerstolpe,
  Meng Zhang, Inbal Avraham-Davidi, Sanja Vickovic, Mor Nitzan, Sai Ma,
  Ayshwarya Subramanian, Michal Lipinski, Jason Buenrostro, Nik~Bear Brown,
  Duccio Fanelli, Xiaowei Zhuang, Evan~Z. Macosko, and Aviv Regev.
\newblock {Deep learning and alignment of spatially resolved single-cell
  transcriptomes with Tangram}.
\newblock \emph{Nature Methods}, 2021.

\bibitem[Cable et~al.(2022)Cable, Murray, Zou, Goeva, Macosko, Chen, and
  Irizarry]{rctd_2022}
Dylan~M. Cable, Evan Murray, Luli~S. Zou, Aleksandrina Goeva, Evan~Z. Macosko,
  Fei Chen, and Rafael~A. Irizarry.
\newblock {Robust decomposition of cell type mixtures in spatial
  transcriptomics}.
\newblock \emph{Nature Biotechnology}, 2022.

\bibitem[Carion et~al.(2026)Carion, Gustafson, Hu, Debnath, Hu, Suris, Ryali,
  Alwala, Khedr, Huang, Lei, Ma, Guo, Kalla, Marks, Greer, Wang, Sun, Rädle,
  Afouras, Mavroudi, Xu, Wu, Zhou, Momeni, Hazra, Ding, Vaze, Porcher, Li, Li,
  Kamath, Cheng, Dollár, Ravi, Saenko, Zhang, and Feichtenhofer]{sam3_2026}
Nicolas Carion, Laura Gustafson, Yuan-Ting Hu, Shoubhik Debnath, Ronghang Hu,
  Didac Suris, Chaitanya Ryali, Kalyan~Vasudev Alwala, Haitham Khedr, Andrew
  Huang, Jie Lei, Tengyu Ma, Baishan Guo, Arpit Kalla, Markus Marks, Joseph
  Greer, Meng Wang, Peize Sun, Roman Rädle, Triantafyllos Afouras, Effrosyni
  Mavroudi, Katherine Xu, Tsung-Han Wu, Yu Zhou, Liliane Momeni, Rishi Hazra,
  Shuangrui Ding, Sagar Vaze, Francois Porcher, Feng Li, Siyuan Li, Aishwarya
  Kamath, Ho~Kei Cheng, Piotr Dollár, Nikhila Ravi, Kate Saenko, Pengchuan
  Zhang, and Christoph Feichtenhofer.
\newblock {SAM 3: Segment Anything with Concepts}.
\newblock In \emph{ICLR}, 2026.

\bibitem[Chen et~al.(2025)Chen, Zhang, Tran, Xiao, Li, Shah, Cheng, Brannan,
  Youker, Lai, Fang, Yang, Le, Abe, Chen, Ma, Chen, Song, Cooke, and
  Wang]{loki_omiclip_2025}
Weiqing Chen, Pengzhi Zhang, Tu~N Tran, Yiwei Xiao, Shengyu Li, Vrutant~V.
  Shah, Hao Cheng, Kristopher~W. Brannan, Keith Youker, Li Lai, Longhou Fang,
  Yu Yang, Nhat-Tu Le, Jun-ichi Abe, Shu-Hsia Chen, Qin Ma, Ken Chen, Qianqian
  Song, John~P. Cooke, and Guangyu Wang.
\newblock {A visual–omics foundation model to bridge histopathology with
  spatial transcriptomics}.
\newblock \emph{Nature Methods}, 2025.

\bibitem[Cho et~al.(2024)Cho, Shin, Hong, Arnab, Seo, and Kim]{cat_seg_2024}
Seokju Cho, Heeseong Shin, Sunghwan Hong, Anurag Arnab, Paul~Hongsuck Seo, and
  Seungryong Kim.
\newblock {CAT-Seg: Cost Aggregation for Open-Vocabulary Semantic
  Segmentation}.
\newblock In \emph{Proceedings of the IEEE/CVF Conference on Computer Vision
  and Pattern Recognition}, 2024.

\bibitem[Gamper et~al.(2020)Gamper, Koohbanani, Benes, Graham, Jahanifar,
  Khurram, Azam, Hewitt, and Rajpoot]{pannuke_2020}
Jevgenij Gamper, Navid~Alemi Koohbanani, Ksenija Benes, Simon Graham, Mostafa
  Jahanifar, Syed~Ali Khurram, Ayesha Azam, Katherine Hewitt, and Nasir
  Rajpoot.
\newblock {PanNuke Dataset Extension, Insights and Baselines}.
\newblock \emph{arXiv preprint}, 2020.

\bibitem[Gao et~al.(2023)Gao, Geng, Zhang, Ma, Fang, Zhang, Li, and
  Qiao]{clip_adapter_2023}
Peng Gao, Shijie Geng, Renrui Zhang, Teli Ma, Rongyao Fang, Yongfeng Zhang,
  Hongsheng Li, and Yu Qiao.
\newblock {CLIP-Adapter: Better Vision-Language Models with Feature Adapters}.
\newblock \emph{International Journal of Computer Vision}, 2023.

\bibitem[Graham et~al.(2019)Graham, Vu, Raza, Azam, Tsang, Kwak, and
  Rajpoot]{hover_net_2019}
Simon Graham, Quoc~Dang Vu, Shan E.~Ahmed Raza, Ayesha Azam, Yee~Wah Tsang,
  Jin~Tae Kwak, and Nasir~M. Rajpoot.
\newblock {HoVer-Net: Simultaneous segmentation and classification of nuclei in
  multi-tissue histology images}.
\newblock \emph{Medical Image Analysis}, 2019.

\bibitem[Graham et~al.(2021)Graham, Jahanifar, Azam, Nimir, Tsang, Dodd, Hero,
  Sahota, Tank, Benes, Wahab, Minhas, Raza, El~Daly, Gopalakrishnan, Snead, and
  Rajpoot]{lizard_2021}
Simon Graham, Mostafa Jahanifar, Ayesha Azam, Mohammed Nimir, Yee-Wah Tsang,
  Katherine Dodd, Emily Hero, Harvir Sahota, Atisha Tank, Ksenija Benes, Noorul
  Wahab, Fayyaz Minhas, Shan E.~Ahmed Raza, Hesham El~Daly, Kishore
  Gopalakrishnan, David Snead, and Nasir~M. Rajpoot.
\newblock {Lizard: A Large-Scale Dataset for Colonic Nuclear Instance
  Segmentation and Classification}.
\newblock In \emph{Proceedings of the IEEE/CVF International Conference on
  Computer Vision (ICCV) Workshops}, 2021.

\bibitem[Graham et~al.(2024)Graham, Vu, Jahanifar, Weigert, Schmidt, Zhang,
  Zhang, Yang, Xiang, Wang, Rumberger, Baumann, Hirsch, Liu, Hong,
  Aviles-Rivero, Jain, Ahn, Hong, Azzuni, Xu, Yaqub, Blache, Piégu, Vernay,
  Scherr, Böhland, Löffler, Li, Ying, Wang, Snead, Raza, Minhas, and
  Rajpoot]{conic_challenge_2024}
Simon Graham, Quoc~Dang Vu, Mostafa Jahanifar, Martin Weigert, Uwe Schmidt,
  Wenhua Zhang, Jun Zhang, Sen Yang, Jinxi Xiang, Xiyue Wang, Josef~Lorenz
  Rumberger, Elias Baumann, Peter Hirsch, Lihao Liu, Chenyang Hong, Angelica~I.
  Aviles-Rivero, Ayushi Jain, Heeyoung Ahn, Yiyu Hong, Hussam Azzuni, Min Xu,
  Mohammad Yaqub, Marie-Claire Blache, Benoît Piégu, Bertrand Vernay, Tim
  Scherr, Moritz Böhland, Katharina Löffler, Jiachen Li, Weiqin Ying, Chixin
  Wang, David Snead, Shan E.~Ahmed Raza, Fayyaz Minhas, and Nasir~M. Rajpoot.
\newblock {CoNIC Challenge: Pushing the frontiers of nuclear detection,
  segmentation, classification and counting}.
\newblock \emph{Medical Image Analysis}, 2024.

\bibitem[Hong et~al.(2026)Hong, Wu, Qiu, Dong, Huang, Lee, Wang, Li, Zhang, Ye,
  Mo, Xue, Wu, Hu, Zhang, Zhan, Li, and Wang]{hong_regional_rna_2026}
Ruoxi Hong, Pin Wu, Yuyue Qiu, Shichen Dong, Yuhan Huang, Kaping Lee, Huifang
  Wang, Mei Li, Cuijuan Zhang, Feng Ye, Shanlan Mo, Siming Xue, Wei Wu, Zheng
  Hu, Weimin Zhang, Qimin Zhan, Guibo Li, and Shusen Wang.
\newblock Geospatial genetic evolution and phenotypic plasticity in
  triple-negative breast cancer.
\newblock \emph{Genome Medicine}, 18:\penalty0 123, 2026.

\bibitem[Hou et~al.(2026)Hou, Yu, Wu, Zhang, Wu, Ying, Zhong, Xu, Wang, Yang,
  Tan, and Song]{spatiocell_2026}
Naiqiao Hou, Yue Yu, Zhaorun Wu, Yanqi Zhang, Jiayun Wu, Bo Ying, Zhixing
  Zhong, Fangfang Xu, Zeyu Wang, Chaoyong Yang, Weihong Tan, and Jia Song.
\newblock {SpatioCell: deep integration of histology and spatial
  transcriptomics for profiling the cellular microenvironment at single-cell
  level}.
\newblock \emph{Science Bulletin}, 2026.

\bibitem[Hu et~al.(2022)Hu, Shen, Wallis, Allen-Zhu, Li, Wang, Wang, and
  Chen]{lora_2022}
Edward~J. Hu, Yelong Shen, Phillip Wallis, Zeyuan Allen-Zhu, Yuanzhi Li, Shean
  Wang, Lu Wang, and Weizhu Chen.
\newblock {LoRA: Low-Rank Adaptation of Large Language Models}.
\newblock In \emph{ICLR}, 2022.

\bibitem[Hunter et~al.(2021)Hunter, Moncada, Weiss, Yanai, and
  White]{tumor_microenvironment_interface_2021}
Miranda~V. Hunter, Reuben Moncada, Joshua~M. Weiss, Itai Yanai, and Richard~M.
  White.
\newblock {Spatially resolved transcriptomics reveals the architecture of the
  tumor-microenvironment interface}.
\newblock \emph{Nature Communications}, 2021.

\bibitem[Hörst et~al.(2024)Hörst, Rempe, Heine, Seibold, Keyl, Baldini,
  Ugurel, Siveke, Grünwald, Egger, and Kleesiek]{cellvit_2024}
Fabian Hörst, Moritz Rempe, Lukas Heine, Constantin Seibold, Julius Keyl,
  Giulia Baldini, Selma Ugurel, Jens Siveke, Barbara Grünwald, Jan Egger, and
  Jens Kleesiek.
\newblock {CellViT: Vision Transformers for precise cell segmentation and
  classification}.
\newblock \emph{Medical Image Analysis}, 2024.

\bibitem[Hörst et~al.(2026)Hörst, Rempe, Becker, Heine, Keyl, and
  Kleesiek]{cellvit_plusplus_2026}
Fabian Hörst, Moritz Rempe, Helmut Becker, Lukas Heine, Julius Keyl, and Jens
  Kleesiek.
\newblock {CellViT++: Energy-efficient and adaptive cell segmentation and
  classification using foundation models}.
\newblock \emph{Computer Methods and Programs in Biomedicine}, 2026.

\bibitem[Janesick et~al.(2023)Janesick, Shelansky, Gottscho, Wagner, Williams,
  Rouault, Beliakoff, Morrison, Oliveira, Sicherman, Kohlway, Abousoud,
  Drennon, Mohabbat, {10x Development Teams}, and
  Taylor]{integrated_xenium_analysis_2023}
Amanda Janesick, Robert Shelansky, Andrew~D. Gottscho, Florian Wagner,
  Stephen~R. Williams, Morgane Rouault, Ghezal Beliakoff, Carolyn~A. Morrison,
  Michelli~F. Oliveira, Jordan~T. Sicherman, Andrew Kohlway, Jawad Abousoud,
  Tingsheng~Yu Drennon, Seayar~H. Mohabbat, {10x Development Teams}, and Sarah
  E.~B. Taylor.
\newblock {High resolution mapping of the tumor microenvironment using
  integrated single-cell, spatial and in situ analysis}.
\newblock \emph{Nature Communications}, 2023.

\bibitem[Jeong et~al.(2026)Jeong, Hu, Kim, Jang, Lee, and Park]{ivaan_2026}
Jaehoon Jeong, Yi Hu, Soopil Kim, Jongseong Jang, Soonyoung Lee, and Sang~Hyun
  Park.
\newblock {IVAAN: Instance-Level Vision-Language Alignment via Attribute-Guided
  Text Prompt Generation for Nuclei Analysis}.
\newblock In \emph{Proceedings of the IEEE/CVF Conference on Computer Vision
  and Pattern Recognition}, 2026.

\bibitem[Kirillov et~al.(2019)Kirillov, He, Girshick, Rother, and
  Dollar]{panoptic_segmentation_2019}
Alexander Kirillov, Kaiming He, Ross Girshick, Carsten Rother, and Piotr
  Dollar.
\newblock {Panoptic Segmentation}.
\newblock In \emph{CVPR}, 2019.

\bibitem[Kirillov et~al.(2023)Kirillov, Mintun, Ravi, Mao, Rolland, Gustafson,
  Xiao, Whitehead, Berg, Lo, Dollar, and Girshick]{sam_2023}
Alexander Kirillov, Eric Mintun, Nikhila Ravi, Hanzi Mao, Chloe Rolland, Laura
  Gustafson, Tete Xiao, Spencer Whitehead, Alexander~C. Berg, Wan-Yen Lo, Piotr
  Dollar, and Ross Girshick.
\newblock {Segment Anything}.
\newblock In \emph{Proceedings of the IEEE/CVF International Conference on
  Computer Vision}, 2023.

\bibitem[Kleshchevnikov et~al.(2022)Kleshchevnikov, Shmatko, Dann, Aivazidis,
  King, Li, Elmentaite, Lomakin, Kedlian, Gayoso, Jain, Park, Ramona, Tuck,
  Arutyunyan, Vento-Tormo, Gerstung, James, Stegle, and
  Bayraktar]{cell2location_2022}
Vitalii Kleshchevnikov, Artem Shmatko, Emma Dann, Alexander Aivazidis,
  Hamish~W. King, Tong Li, Rasa Elmentaite, Artem Lomakin, Veronika Kedlian,
  Adam Gayoso, Mika~Sarkin Jain, Jun~Sung Park, Lauma Ramona, Elizabeth Tuck,
  Anna Arutyunyan, Roser Vento-Tormo, Moritz Gerstung, Louisa James, Oliver
  Stegle, and Omer~Ali Bayraktar.
\newblock {Cell2location maps fine-grained cell types in spatial
  transcriptomics}.
\newblock \emph{Nature Biotechnology}, 2022.

\bibitem[Kull et~al.(2019)Kull, Perello-Nieto, Kängsepp, Silva~Filho, Song,
  and Flach]{dirichlet_calibration_2019}
Meelis Kull, Miquel Perello-Nieto, Markus Kängsepp, Telmo Silva~Filho, Hao
  Song, and Peter Flach.
\newblock {Beyond temperature scaling: Obtaining well-calibrated multiclass
  probabilities with Dirichlet calibration}.
\newblock In \emph{NeurIPS}, 2019.

\bibitem[Liu et~al.(2025)Liu, Xue, Cao, Shen, Lu, Li, Chen, and
  Chen]{medsam3_2025}
Anglin Liu, Rundong Xue, Xu~R. Cao, Yifan Shen, Yi Lu, Xiang Li, Qianqian Chen,
  and Jintai Chen.
\newblock {MedSAM3: Delving into Segment Anything with Medical Concepts}.
\newblock \emph{arXiv preprint}, 2025.

\bibitem[Ma et~al.(2024)Ma, He, Li, Han, You, and Wang]{medsam_2024}
Jun Ma, Yuting He, Feifei Li, Lin Han, Chenyu You, and Bo Wang.
\newblock {Segment anything in medical images}.
\newblock \emph{Nature Communications}, 2024.

\bibitem[Merritt et~al.(2020)Merritt, Ong, Church, Barker, Danaher, Geiss,
  Hoang, Jung, Liang, McKay-Fleisch, Nguyen, Norgaard, Sorg, Sprague, Warren,
  Warren, Webster, Zhou, Zollinger, Dunaway, Mills, and
  Beechem]{merritt_multiplex_2020}
C.~R. Merritt, G.~T. Ong, S.~E. Church, K. Barker, P. Danaher, G. Geiss, M.
  Hoang, J. Jung, Y. Liang, J. McKay-Fleisch, K. Nguyen, Z. Norgaard, K. Sorg,
  I. Sprague, C. Warren, S. Warren, P.~J. Webster, Z. Zhou, D.~R. Zollinger,
  D.~L. Dunaway, G.~B. Mills, and J.~M. Beechem.
\newblock Multiplex digital spatial profiling of proteins and {RNA} in fixed
  tissue.
\newblock \emph{Nature Biotechnology}, 38\penalty0 (5):\penalty0 586--599,
  2020.

\bibitem[Moses and Pachter(2022)]{moses_museum_2022}
Lambda Moses and Lior Pachter.
\newblock Museum of spatial transcriptomics.
\newblock \emph{Nature Methods}, 19\penalty0 (5):\penalty0 534--546, 2022.

\bibitem[Pachitariu et~al.(2025)Pachitariu, Rariden, and
  Stringer]{cellpose_sam_2025}
Marius Pachitariu, Michael Rariden, and Carsen Stringer.
\newblock {Cellpose-SAM: superhuman generalization for cellular segmentation}.
\newblock \emph{bioRxiv preprint}, 2025.

\bibitem[Qian et~al.(2026)Qian, Nie, Chen, Zhang, and
  Wen]{simple_vilmedsam_2026}
Chengcan Qian, Dong Nie, Geng Chen, Daoqiang Zhang, and Xuyun Wen.
\newblock {Simple-ViLMedSAM: Simple Text Prompts Meet Vision-Language Models
  for Medical Image Segmentation}.
\newblock In \emph{CVPR}, 2026.

\bibitem[Radford et~al.(2021)Radford, Kim, Hallacy, Ramesh, Goh, Agarwal,
  Sastry, Askell, Mishkin, Clark, Krueger, and Sutskever]{clip_2021}
Alec Radford, Jong~Wook Kim, Chris Hallacy, Aditya Ramesh, Gabriel Goh,
  Sandhini Agarwal, Girish Sastry, Amanda Askell, Pamela Mishkin, Jack Clark,
  Gretchen Krueger, and Ilya Sutskever.
\newblock {Learning Transferable Visual Models From Natural Language
  Supervision}.
\newblock In \emph{Proceedings of the 38th International Conference on Machine
  Learning (ICML), PMLR 139:8748–8763}, 2021.

\bibitem[Schürch et~al.(2020)Schürch, Bhate, Barlow, Phillips, Noti, Zlobec,
  Chu, Black, Demeter, McIlwain, Kinoshita, Samusik, Goltsev, and
  Nolan]{cellular_neighborhoods_2020}
Christian~M. Schürch, Salil~S. Bhate, Graham~L. Barlow, Darci~J. Phillips,
  Luca Noti, Inti Zlobec, Pauline Chu, Sarah Black, Janos Demeter, David~R.
  McIlwain, Shigemi Kinoshita, Nikolay Samusik, Yury Goltsev, and Garry~P.
  Nolan.
\newblock {Coordinated Cellular Neighborhoods Orchestrate Antitumoral Immunity
  at the Colorectal Cancer Invasive Front}.
\newblock \emph{Cell}, 2020.

\bibitem[Ståhl et~al.(2016)Ståhl, Salmén, Vickovic, Lundmark, Navarro,
  Magnusson, Giacomello, Asp, Westholm, Huss, Mollbrink, Linnarsson, Codeluppi,
  Åke Borg, Pontén, Costea, Sahlén, Mulder, Bergmann, Lundeberg, and
  Frisén]{spatial_transcriptomics_2016}
Patrik~L. Ståhl, Fredrik Salmén, Sanja Vickovic, Anna Lundmark,
  José~Fernández Navarro, Jens Magnusson, Stefania Giacomello, Michaela Asp,
  Jakub~O. Westholm, Mikael Huss, Annelie Mollbrink, Sten Linnarsson, Simone
  Codeluppi, Åke Borg, Fredrik Pontén, Paul~Igor Costea, Pelin Sahlén, Jan
  Mulder, Olaf Bergmann, Joakim Lundeberg, and Jonas Frisén.
\newblock {Visualization and analysis of gene expression in tissue sections by
  spatial transcriptomics}.
\newblock \emph{Science}, 2016.

\bibitem[Vahid et~al.(2023)Vahid, Brown, Steen, Zhang, Jeon, Kang, Gentles, and
  Newman]{cytospace_2023}
Milad~R. Vahid, Erin~L. Brown, Chloé~B. Steen, Wubing Zhang, Hyun~Soo Jeon,
  Minji Kang, Andrew~J. Gentles, and Aaron~M. Newman.
\newblock {High-resolution alignment of single-cell and spatial transcriptomes
  with CytoSPACE}.
\newblock \emph{Nature Biotechnology}, 2023.

\bibitem[Williams et~al.(2022)Williams, Lee, Asatsuma, Vento-Tormo, and
  Haque]{williams_introduction_2022}
Cameron~G. Williams, Hyun~Jae Lee, Takahiro Asatsuma, Roser Vento-Tormo, and
  Ashraful Haque.
\newblock An introduction to spatial transcriptomics for biomedical research.
\newblock \emph{Genome Medicine}, 14\penalty0 (1):\penalty0 68, 2022.

\bibitem[Xu et~al.(2023)Xu, Zhang, Wei, Hu, and Bai]{side_adapter_network_2023}
Mengde Xu, Zheng Zhang, Fangyun Wei, Han Hu, and Xiang Bai.
\newblock {Side Adapter Network for Open-Vocabulary Semantic Segmentation}.
\newblock In \emph{Proceedings of the IEEE/CVF Conference on Computer Vision
  and Pattern Recognition}, 2023.

\end{thebibliography}
